\documentclass[conference]{IEEEtran}
\IEEEoverridecommandlockouts

\usepackage{cite}
\usepackage{amsmath,amssymb,amsfonts}
\usepackage{algorithmic}
\usepackage{graphicx}
\usepackage{textcomp}
\usepackage{xcolor}
\usepackage{url}
\usepackage{tikz}
\usetikzlibrary{arrows.meta,positioning,fit,backgrounds,shapes.geometric}
\usepackage{booktabs,array}  
\usepackage{orcidlink}
\def\BibTeX{{\rm B\kern-.05em{\sc i\kern-.025em b}\kern-.08em
    T\kern-.1667em\lower.7ex\hbox{E}\kern-.125emX}}
    
\begin{document}

\title{Detecting Student Misalignment through the Analysis of Interactions with an Educational Chatbot}

\author{%
 \IEEEauthorblockN{%
   Maria-Teresa Segarra Montesinos and
   Grégory Smits%
 }
 \IEEEauthorblockA{%
   \textit{Lab-STICC, UMR CNRS 6285} \\
   \textit{IMT-Atlantique} \\
   Brest, France \\
   \{mt.segarra, gregory.smits\}@imt-atlantique.fr%
 }
}

\maketitle

\begin{abstract}
As students increasingly rely on AI chatbots to support their learning, teachers lose visibility over classroom activities and struggle to detect when a student's questions drift from the ongoing activity. This paper proposes a transparent method to detect such misalignment between the topics of students' question and the current learning activity. A Knowledge Graph (KG) models the learning materials, their objectives as linked Knowledge Components (KCs), and prerequisite relations; misalignment is then identified by extracting the KCs of a student query and comparing them to those expected by the current activity. While LLM-based methods have become the de facto standard for analyzing educational text, our experiments show that a formal KG-based approach reaches comparable accuracy at significantly lower computational cost, while providing explainable insight into the nature and origin of each misalignment. Acting as a structured bridge between student understanding and instructional intent, the KG supports teacher-in-the-loop supervision and targeted interventions, helping educators retain agency in AI-augmented classrooms.

\end{abstract}


\section{Introduction}
In traditional classroom settings, student--teacher interactions help identify misalignment, where a learner's understanding deviates from the expected trajectory, and enable timely intervention. The rising use of educational chatbots may reduce such direct interactions~\cite{essel2022impact}, making early identification of struggling students harder. Recent studies use LLMs to detect such misalignments, but their lack of transparency limits their use in education, where teachers need intelligible insights. This raises our research question: how can student misalignment be determined from chatbot interactions in a way that is efficient and transparent for teachers?

We define misalignment as a discrepancy between the Knowledge Components (KCs) of a student query and those describing the objectives of the ongoing pedagogical activity, and hypothesize that a Knowledge Graph (KG)-driven strategy can make its detection trustworthy, efficient, and transparent while minimizing reliance on black-box LLMs. By explicitly encoding the pedagogical context, the KG provides a grounded framework for comparing the KCs of queries and activities, enabling fine-grained, explainable detection.

This paper makes two contributions: (1) a method combining an LLM-based encoder with KG-driven analysis to identify the KCs of student queries while keeping the analysis grounded in the curriculum's structure; and (2) a comparative metric quantifying the alignment between query KCs and the activity's objectives, providing a principled basis for spotting gaps in understanding. Experiments with fourth-year engineering students show it outperforms purely LLM-based approaches while offering greater transparency.

The rest of the paper is organized as follows. Section~\ref{sec:relatedworks} reviews related work, Section~\ref{sec:contributions} details our two contributions, and Section~\ref{sec:experiments} reports the experimental results on a fourth-year engineering teaching unit. Section~\ref{sec:discussion} discusses the findings and limitations, and Section~\ref{sec:conclusion_perspectives} concludes. The corpus and code are publicly available (Section~\ref{sec:reproducibility}).

\section{Related Work}
\label{sec:relatedworks}

Educational chatbots are increasingly studied not only as question-answering tools but as sources of evidence about student learning; reviews show they span teaching, peer, and service roles, yet evaluations focus on learning support and satisfaction rather than explicit diagnosis of conceptual misalignment~\cite{kuhail2023interacting}.

Student misalignment can be understood as a mismatch between a learner's current knowledge and the knowledge targeted by an activity, manifesting as missing prerequisites, misconceptions, or inactive knowledge. Detecting it requires locating where understanding diverges from pedagogical expectations rather than merely scoring final correctness. Recent work exploits student--AI interactions as behavioral signals and uses LLMs to identify the KCs involved in each dialogue turn and trace student knowledge over time~\cite{scarlatos2025exploring}. Such approaches, however, remain largely descriptive or heavily LLM-driven, delegating diagnosis to agents whose reasoning is only weakly exposed to teachers, and they seldom perform an explicit comparison between the concepts a student raises and those targeted by the ongoing activity.

A complementary line of work models educational content as a structured knowledge graph or ontology: KnowEdu builds subject graphs by mining instructional concepts and relations~\cite{chen2018knowedu}, and ontologies such as EduCOR organize resources for learning-path recommendation~\cite{ilkou2021educor}. These target resource organization, recommendation, or automatic KG population rather than diagnosing, at query time, whether a request aligns with the current activity. Our approach differs in two ways: the schema is minimal and teacher-authored (learning materials, sections, KCs, prerequisite relations), keeping the graph interpretable and maintainable by instructors; and it is used not to recommend content but to compute a signed, prerequisite-aware measure distinguishing under- from over-preparation --- a directional distinction, and in particular the over-preparation and topic-drift cases, that prior work rarely targets and that matters for chatbots used as teaching assistants rather than full tutors.

\subsection*{Knowledge Component Extraction}
Knowledge Components (KCs) are atomic units of competence, each tied to a learning task and independently assessable; student utterances must be mapped to them before any alignment comparison, making KC extraction a core enabling step. Most methods assume KC labels are available, even though manual labeling is costly and hard to scale~\cite{ding2025tagging}. Recent work extracts KCs automatically from student questions. LLM-based binary tagging casts the task as zero-shot chain-of-thought classification and shows good accuracy on unsupervised math data but are limited to single-KC decisions~\cite{li2024automate}. Masked-language-model tagging enables multi-label assignment in low-data settings~\cite{wei2022prompt}, and classification-based tagging fine-tunes RoBERTa with hierarchical label-semantic attention for robust performance at the cost of extensive labeled data and a fixed ontology~\cite{ding2025tagging}. For real-time detection with chatbots acting as teaching assistants, the extraction method must balance data availability, data dimensionality, and transparency; our strategy therefore requires no large labeled dataset, relying instead on the teacher-defined KG.

\section{Student Misalignment Detection}
\label{sec:contributions}

\subsection{Formalizing Student Misalignment Detection}
\label{sec:formal}

We consider a student working on a specific learning material (e.g., an exercise or a reading section) and issuing a textual query $q$
to an educational chatbot while doing so. Each material operationalizes the KCs the student is expected to acquire at that stage, so the current material constrains what counts as relevant help-seeking. The goal of misalignment detection is to assess whether $q$
is aligned with the material being worked on, formalized through a function:

\begin{equation}
    \delta :  \mathcal Q \times \mathcal C \rightarrow [-1, 1] \cup \{+\infty\}.
\end{equation}
where $\mathcal Q$ denotes the space of student queries and $\mathcal C$ the set of learning materials in the teaching unit. The value $\delta(q,c)$ measures the alignment between $q$ and the KCs relevant to material $c$.
A value $\delta(q,c) = 0$ means the query aligns with the KCs required by the current material. Negative values indicate reliance on prerequisite KCs, suggesting the student lacks assumed background; positive finite values indicate KCs introduced in later materials, reflecting premature exploration of advanced content. The specific value $\delta(q,c) = +\infty$ is reserved for queries outside the curricular neighborhood of $c$ (no prerequisite path; see Section~\ref{sec:contributions}), treated as out of scope rather than as a graded under- or over-preparation.


\subsection{Educational Context Modeling}
\label{sec:kg}
Educational knowledge is the foundational reference for modeling the pedagogical intent of each learning material and the relationships among materials. We rely on teacher expertise for its construction and keep the modeling requirements minimal: the structure of the learning materials, their prerequisite relations, and the KCs attached to each.
 
Let $\mathcal {KG} = (\mathcal E, \mathcal R)$ be a knowledge graph of entities $\mathcal E$ and relations $\mathcal R$, with three entity types:
\begin{itemize}
  \item Learning materials $\mathcal C=\{c_1,c_2,\dots\}$: the fine-grained pedagogical resources making up a teaching unit (a lecture, an exercise sheet, a practice activity). We use \emph{learning material} as the canonical term for elements of $\mathcal C$. 
  \item Sections $\mathcal S=\{s_1,s_2,\dots\}$: subdivisions within a learning material.
  \item KCs $\mathcal K=\{k_1,k_2,\dots\}$: atomic units of knowledge that can be independently mastered and assessed.
\end{itemize}
 
Given a $\mathcal {KG}$, the following relations between entities are considered available:
\begin{itemize}
    \item $prereq$ $\subseteq \mathcal C \times \mathcal C$, $(c_i,c_j) \in \mathrm{prereq}$ means that $c_j$ {\it is a prerequisite of} $c_i$,
    \item $hassection$  $\subseteq \mathcal C\times \mathcal S$, $(c,s) \in \mathrm{hassection}$ means that $s$ {\it is a section of} $c$.
    \item $covers$ $\subseteq \mathcal S \times \mathcal K$, $(s,k)\in\mathrm{covers}$ means that $s$ {\it addresses KC} $k$.
\end{itemize}
 
The pedagogical scope of a learning material $c$ is the set of KCs it covers:
\[
  \text{KC}(c)=\{k\in \mathcal K\mid\exists s,
  \, (c,s)\in\mathrm{hassection}\land(s,k)\in\mathrm{covers}\},
\]
 
$prereq$ is non-reflexive, antisymmetric, and transitive~\cite{bai2025prerequisite}, forming a directed acyclic graph over $\mathcal C$.
 
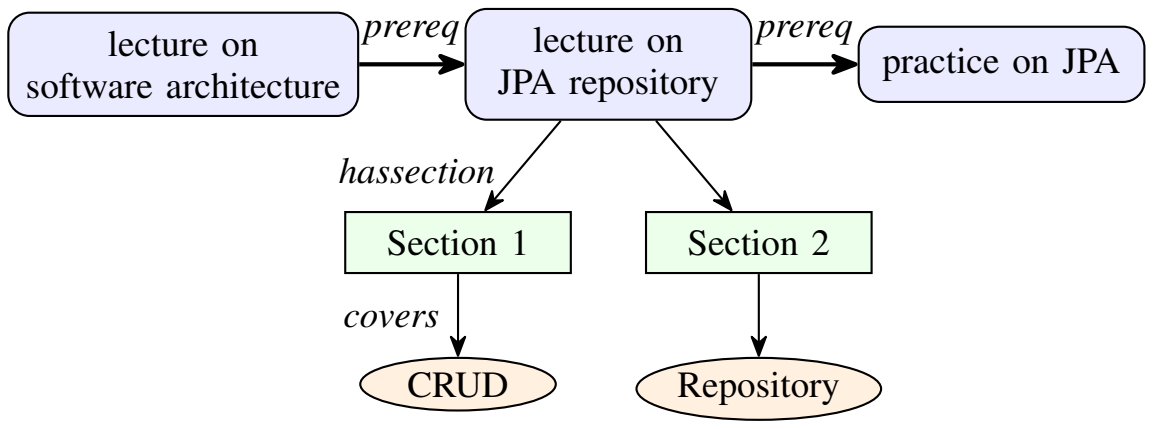
\begin{figure}[ht]
\centering
\resizebox{0.85\columnwidth}{!}{%
\begin{tikzpicture}[
    >={Stealth[round]},
    font=\scriptsize,
    material/.style={draw, rounded corners, fill=blue!8, minimum width=1.9cm, minimum height=0.5cm, align=center},
    section/.style={draw, fill=green!8, minimum width=1.5cm, minimum height=0.4cm, align=center},
    kc/.style={draw, ellipse, fill=orange!12, minimum width=1.3cm, minimum height=0.35cm, align=center, inner sep=1pt},
    prereq/.style={->, thick},
    node distance=0.4cm and 0.7cm
]
\node[material] (norm) {lecture on\\software architecture};
\node[material, right=of norm] (advnorm) {lecture on\\JPA repository};
\node[material, right=of advnorm] (jpa) {practice on JPA};
 
\draw[prereq] (norm) -- node[above, midway] {\itshape prereq} (advnorm);
\draw[prereq] (advnorm) -- node[above, midway] {\itshape prereq} (jpa);
 
\node[section, below=0.6cm of advnorm, xshift=-1.0cm] (s1) {Section 1};
\node[section, below=0.6cm of advnorm, xshift=1.0cm] (s2) {Section 2};
\draw[->] (advnorm) -- node[left, pos=0.55, xshift=-1pt] {\itshape hassection} (s1);
\draw[->] (advnorm) -- (s2);
 
\node[kc, below=0.55cm of s1] (kc1) {CRUD};
\node[kc, below=0.55cm of s2] (kc2) {Repository};
\draw[->] (s1) -- node[left, pos=0.55] {\itshape covers} (kc1);
\draw[->] (s2) -- (kc2);
\end{tikzpicture}%
}
\caption{A fragment of the educational KG. Learning materials (blue) are linked by prerequisite relations; each is decomposed into sections (green), which cover KCs (orange). Here the \emph{lecture on JPA repository} has \emph{lecture on software architecture} as a prerequisite and covers KCs such as the CRUD pattern and JPA Repository.}
\label{fig:kg}
\end{figure}

Figure~\ref{fig:kg} shows a fragment of such a graph.
 
Misalignment detection uses the transitive closure of the $prereq$ at a material $c$: $\text{pre}^*(c)$ denotes all direct and indirect prerequisites of $c$, with $c \in \text{pre}^*(c)$. 
 
According to the prerequisite graph, $prepos(c, c')$ quantifies the relative prerequisite position of $c'$ with respect to $c$ - prerequisite, dependent, or unrelated - normalized by the depth of the prerequisite graph:
 
\begin{align}
    \label{eq:prepos}
    \text{prepos}(c, c') =    
    \begin{cases}
        0 & \text{if } c = c' \\
        -\frac{l(c', c)}{\max_{c'' \in \text{pre}^*(c)} l(c'', c)} & \text{if}\, c' \in \text{pre}^*(c)\\
        \frac{l(c, c')}{\max_{c'' \in \text{pre}^*(c')} l(c', c'')} & \text{if}\, c \in \text{pre}^*(c')\\
         +\infty & \text{otherwise}.
    \end{cases}
\end{align}
 
where $l(c,c')$ denotes the length of the shortest path from $c$ to $c'$ in the prerequisite graph.
 

For notational simplicity, we extend the $covers$ relation with a binary indicator $covers^*(c,k)$, equal to $1$ if some section $s$ of $c$ covers $k$, and $0$ otherwise.

\subsection{KG-centric Misalignment Detection}
In the proposed approach, misalignment is primarily defined as a comparison between the KCs involved in a student query $q$ and the pedagogical scope of the learning material $c$, i.e., $\text{KC}(c)$, with which the student is currently engaged. For notational convenience, we also denote by $\text{KC}(q)$ the set of KCs associated with a query $q$, despite the inherent difference in nature between textual queries and structured learning materials. Operationalizing the measure $\delta$ requires (i) quantifying the relevance of a KC within a material, (ii) inferring the KCs referred to in a query, and (iii) comparing the two KC sets.

\paragraph{KC relevance within a learning material}
In the $\mathcal {KG}$, KCs are attached to a material's sections via $covers$, but the KCs in a material, i.e., $\text{KC}(c)$, do not contribute equally to its pedagogical objectives: some are prerequisite concepts merely reused, others are new concepts central to $c$. A query bearing on prerequisite learning material may thus signal misalignment, all the more so when the KC has been repeatedly covered in prerequisites and is assumed mastered. We therefore weight each KC $k$ by a material-specific importance $\omega_c(k)$ that raises KCs central and specific to $c$ while down-weighting those already extensively covered earlier, via a decay-aware TF-IDF-inspired scheme~\cite{marwah2020term}:
 
\begin{equation}
\label{eq:wkc}
  \omega_c(k)
  = \text{KCF}(k,c) \times \text{IKCF}(k,c),
\end{equation}
where $\mathrm{KCF}(k,c)$ is the normalized within-material coverage (see equation~\ref{eq:kcf}) and $\mathrm{IKCF}(k,c)$ its inverse with an accumulative linear decay factor.
 
\begin{multline}
    \label{eq:kcf}
  KCF(k,c) = \\ 
  \frac{|\{s \in \mathcal S, \text{st.}\, (c,s) \in hassection \wedge (s,k) \in covers\}|}{\sum_{s \in \mathcal S,  \text{st.}\, (c,s) \in hassection} |\{k' \in \mathcal K, \text{st.}\, (s,k') \in covers\}|},
  \end{multline}
 
\begin{multline}
    \label{eq:fikcf}        
    IKCF(k,c) =\\
    \log_2\!\left(2 - \dfrac{\sum_{c'\in pre^*(c)} l(c',c)\times covers^*(c',k)}{1+\sum_{c'\in pre^*(c)} l(c',c)}\right).
\end{multline}
 
$IKCF$ measures distance-weighted prior coverage across the prerequisite closure of $c$: it equals 1 when $k$ appears in no prerequisite (no penalty) and decreases as $k$ is covered more extensively in prerequisites, with more distant occurrences weighing more.

\paragraph{KC extraction from student interactions}
While each material's KCs are explicit in the $\mathcal {KG}$, those underlying a query must be inferred. Queries and section descriptions are encoded into a shared semantic space and similarity search retrieves the sections closest to the query: the KCs associated with these sections are used to estimate the KCs targeted by the query. Concretely, a vector database stores every section embedding $e_s \in \mathbb R^n$ indexed by its $\mathcal {KG}$ node. A query $q$ is encoded into an embedding $e_q \in \mathbb{R}^n$, and the $T$ most similar sections $S^T \subseteq \mathcal{S}$ are retrieved:
 
\begin{equation}
    \label{eq:mapping_query_sections}
    S^{T} = \operatorname{arg\,top}_{T, s\in \mathcal S} \, \text{sim}(e_q, e_s),
\end{equation}
where $T$ is a hyperparameter and $\text{sim}(e_q,e_s)=\max\!\left(0, \frac{e_q \cdot e_s}{\|e_q\|\,\|e_s\|}\right)$ is the cosine similarity projected onto $[0,1]$. The query's KCs aggregate those of the retrieved sections:
 
\begin{equation}
    \label{eq:KCq}
    \text{KC}(q) = \bigcup_{s \in S^{T}} \text{KC}(s),
\end{equation}
where $KC(s)$ denotes the set of KCs associated with section $s$ in the $\mathcal {KG}$.
 
Each KC is further given a query-specific weight $\omega_q(k)$, high when the query closely matches sections covering $k$ and $k$ is important in its material:
 
\begin{equation}
    \label{eq:wq}
    \omega_q(k) = \max_{s \in S^{T}} \min(\omega_{c_s}(k), sim(e_q,e_s)).
\end{equation}
where $c_s$ is the learning material containing $s$. A KC is thus activated only when some retrieved section is both semantically relevant ($sim$) and pedagogically important ($\omega_{c_s}$): the $\max$ aggregates evidence across sections, the $\min$ requires both conditions.
 
\paragraph{(Mis)Alignment detection}
Misalignment compares the query's activated KCs, $\text{KC}(q)$, with those of the current material, $\text{KC}(c)$, through an inclusion-style measure:
  
\begin{equation}
    \label{eq:simkc}
    \text{simkc}\left( q, c \right) =  \frac{ \sum_{k \in \text{KC}(q)} \min(\omega_q(k), \omega_c(k))}{\sum_{k \in \text{KC}(q)} \omega_q(k)},
\end{equation}
ranging in $[0,1]$, higher meaning $c$ covers more of $q$ conceptually. The misalignment function $\delta$ (see section~\ref{sec:formal}) is then: 
 
\begin{equation}
    \label{eq:misalign}
    \delta\left( q, c \right) = \text{prepos}(c, c^*) \times | \text{simkc}(q, c) - \text{simkc}(q, c^*)|,
\end{equation}
where $c^*$ corresponds to the learning material whose KCs best align with those activated by the query $q$: $$c^* = \arg\max_{c \in \mathcal C} \text{simkc}(q, c).$$
 
The magnitude $\left|\text{simkc}(q,c)-\text{simkc}(q,c^*)\right|$ measures the mismatch between $c$ and the best-aligning material $c^*$, while $prepos(c,c^*)$ gives its direction: negative for prerequisite (behind), positive for advanced (ahead), and $+\infty$ when no prerequisite path links them (out of scope). This matches the codomain $[-1,1]\cup\{+\infty\}$: on finite branches $prepos(c,c^*)\in[-1,1]$ and $\text{simkc}(\cdot)\in[0,1]$ (Eqs.~\ref{eq:prepos},~\ref{eq:simkc}), so the product lies in $[-1,1]$.
 
\section{Experimentation}
\label{sec:experiments}

This study was conducted in a French engineering school with fourth-year students. Over a three-week period and two assessment sessions, a Graph-RAG educational chatbot supported 61 students across two campuses, collecting each query together with the identifier of the current learning material. Teachers manually built a KG of the teaching unit following Section~\ref{sec:kg}; crucially, the two assessment sessions were themselves modeled as learning materials, decomposed into sections and linked by prerequisite relations to the materials they presuppose, so that a query targeting a prerequisite material directly signals a potential learning gap. The KG comprises 55 learning materials, 212 sections, and 282 KCs (about five sections per material, seven KCs per section).

The collected dataset contains 109 query/material pairs, each annotated by two teachers as aligned, misaligned, or advanced (59/32/17); queries relevant to other materials were duplicated accordingly. To enlarge the corpus, further misaligned and advanced pairs were generated by re-associating aligned queries with materials located at least two prerequisite hops later (misaligned) or earlier (advanced), yielding 112 aligned, 211 misaligned, and 20 advanced pairs. Table~\ref{tab:corpus} shows representative examples.

\begin{table}[ht]
\centering
\caption{Examples of Questions, their Matching Learning Materials and a Misalignment Flag}
\label{tab:corpus}

\begin{tabular}{>{\raggedright\arraybackslash}p{4cm}>{\raggedright\arraybackslash}p{2.4cm}c}
\toprule

 \textbf{Question} & \textbf{Matching learning materials}  & \textbf{Misaligned} \\
\midrule
What is the difference between a class and a component?& lecture on JPA repository & yes\\
How to use MappedBy annotation?&practice on JPA & no\\
How to choose between @Controller and @RestController?&lecture on software architecture&yes (adv)\\
\bottomrule
\end{tabular}
\end{table}

\subsection{KC Extraction Task}
The KC extraction step (Eq.~\ref{eq:KCq}) is evaluated first, as it is the backbone of the approach. For 49 queries drawn from the 109, the two teachers enumerated the referenced KCs (mean 4.65 per query, range 1--14, std.=2.65). \textit{KGC} is compared with four baselines: \textit{String Sim}, a lexical Levenshtein matcher (threshold 0.2) used as a lower bound; \textit{LLM}, which prompts the model with the full KC list following~\cite{li2024automate}; and its \textit{CoT}~\cite{wei2022chain} and \textit{SR} variants, which add chain-of-thought reasoning and self-refinement. Fine-tuning or few-shot approaches~\cite{ding2025tagging} were excluded given the dataset size. LLM baselines were run with \textit{llama3}, \textit{qwen3}, and \textit{mistral-small}; \textit{KGC} uses \textit{qwen3} embeddings indexed with FAISS, which performed best on our French-language content. Hyperparameters ($T=4$, $\text{NB\_NOTIONS\_TOPK}=7$, close to the mean sections-per-material and KCs-per-section) were set by sensitivity analysis. Full model configurations and the prompts used for all LLM variants are provided in the supplementary material (Section~\ref{sec:reproducibility}).
 
\subsection{Results}

\paragraph{KC retrieval evaluation}
Each method returns its top-$\text{\{NB\_NOTIONS\_TOPK\}}$ KCs ranked by weight (Eq.~\ref{eq:wq}), compared against the ground-truth set $\text{KC*}(q)$ using \textit{HIT@N} (presence of relevant KCs in the top $N$) and \textit{NDCG@N} (rank-weighted), for which higher is better. Table~\ref{tab:perfkce} reports several values of $N$ around the mean number of KCs per section. Without any training or fine-tuning, \textit{KGC} consistently outperforms the LLM baselines across all metrics, and Table~\ref{tab:eff} shows it also achieves substantially lower per-query inference time, making it both accurate and efficient.

\begin{table}[ht]
\centering
\caption{Performance Metrics on KCs Extraction from Queries}
\label{tab:perfkce}
\begin{tabular}{lccc}
\toprule
\textbf{Methods} & \textbf{HIT@4}& \textbf{NDCG@4}& \textbf{HIT@7}   \\
\midrule
\textit{KGC} & \textbf{0.5359} & \textbf{0.6573} & \textbf{0.6477}   \\
\textit{String Sim}   & 0.1239 &  0.1925 & 0.1239    \\
\textit{LLM}                 & 0.1866 &  0.2151 & 0.1954    \\
\textit{CoT}             & 0.1599   & 0.2373 & 0.2465  \\
\textit{SR}              &   0.2583  &  0.3900 & 0.1444   \\
 
\toprule
 
\textbf{Methods} & \textbf{NDCG@7}& \textbf{HIT@10}& \textbf{NDCG@10} \\
\midrule
\textit{KGC}  & \textbf{0.6473} & \textbf{0.7060} & \textbf{0.6567}     \\
\textit{String Sim}   & 0.1770 & 0.1239 & 0.1752      \\
\textit{LLM}                 & 0.2064 & 0.2510 & 0.2376   \\
\textit{CoT}           & 0.2647 & 0.2634 & 0.2614   \\
\textit{SR}             & 0.2075  & 0.1833 & 0.2119     \\
\bottomrule
\end{tabular}
\end{table}

\begin{table}[ht]
\centering
\caption{Efficiency of Different Methods}
\label{tab:eff}
\begin{tabular}{lccccc}
\toprule
& \textbf{\it KGC} & \textbf{\it String Sim}& \textbf{\it LLM}& \textbf{\it CoT} & \textbf{\it SR} \\
\midrule
 \textbf{Time in s.}  &  0.35 & \textbf{0.035}     &1.51 &17.3& 25.81 \\
\bottomrule
\end{tabular}
\end{table}

\paragraph{Misalignment evaluation}
The inferred KCs feed Eq.~\ref{eq:misalign} to score each query against the material the student was working on; the LLM baselines use the same prompting scheme, with the candidate learning materials supplied instead of the KC list (details in the supplementary material, Section~\ref{sec:reproducibility}). Grouping misaligned and advanced queries as the positive class and aligned ones as the negative class, Table~\ref{tab:misalignment} reports precision, recall and F1.
 
The proposed approach, combining semantic query--material mapping with KG-based reasoning, consistently outperforms all LLM strategies. Notably, chain-of-thought and self-refinement bring no gain here: the added context seems to push the models toward finding alignment even for prerequisite or advanced queries, raising false negatives and lowering both precision and recall.
  
\begin{table}[ht]
\centering
\caption{Performance of the Misalignment Detection}
\label{tab:misalignment}
\begin{tabular}{lccc}
\toprule
\textbf{Method} & \textbf{Precision} & \textbf{Recall} & \textbf{F1} \\
\midrule
\textit{ KGC}             & \textbf{0.7870} & \textbf{0.9437}          & \textbf{0.8583} \\
\textit{ LLM}       & 0.6682          & 0.8545          & 0.7500          \\
\textit{ CoT} & 0.4645          & 0.8673          & 0.6049          \\
\textit{ SR}  & 0.4834          & 0.8870 & 0.6258          \\
\bottomrule
\end{tabular}
\end{table}

\section{Discussion}
\label{sec:discussion}
 
The experimental results show that a transparent KG-driven approach can match, and in several cases exceed, LLM-based methods on both KC extraction and misalignment detection, while providing explicit reasoning grounded in curricular structure and prerequisite relations. This lets teachers interpret each prediction and identify the concepts responsible for a detected misalignment --- particularly valuable since misalignment detection underpins downstream tasks such as adaptive activity recommendation, teacher intervention, and mastery estimation in Intelligent Tutoring Systems. From an educational standpoint, recall is the most critical criterion, as missing a struggling student is costly; all methods achieve higher recall than precision (Table~\ref{tab:misalignment}), reflecting a bias toward flagging rather than overlooking potential misalignment.
 
These results should nonetheless be read in light of how the corpus was built. Only a subset of the misaligned and advanced pairs comes from real interactions; the rest were generated by re-associating authentic queries with earlier or later learning materials using prerequisite-graph distance. Since the method scores alignment from that same graph, these synthetic pairs share structural assumptions with the mechanism under evaluation and may favor graph-based approaches; they are thus better seen as a curriculum-consistent extension than an independent test set, with the observed interactions remaining the most reliable evidence.
 
A qualitative analysis of the misaligned queries wrongly classified as aligned reveals a common pattern: many refer to concepts genuinely relevant to the current material, the misalignment arising instead from a query formulation that reveals a misunderstanding or an inappropriate intent. This suggests modeling KCs not only as conceptual entities but also by their cognitive level (e.g., Bloom's taxonomy), so that the KG can distinguish materials introducing a notion from those requiring its application, and misalignment detection can account for the level of mastery a material expects.

\section{Conclusion and Perspectives}
\label{sec:conclusion_perspectives}

We proposed a transparent approach for detecting misalignment between student queries submitted to an educational chatbot and the ongoing pedagogical activity. It structures a teaching unit's learning materials and knowledge components as a teacher-authored knowledge graph linked by prerequisite relations, and derives misalignment decisions directly from this structure. Evaluated on real data from an engineering program, it consistently outperforms LLM-based baselines at significantly lower computational cost, though the limited dataset size constrains the statistical significance of the results.
 
A key direction for improvement is a more precise and principled definition of KCs and a more systematic methodology for distributing them across learning materials, as the current fine granularity limits their interpretability and consistency. Future work will draw on instructional-design principles for structuring learning materials and on methodologies grounded in cognitive task analysis and empirical learning data for identifying and formalizing relevant KCs.

\subsection*{Reproducibility and Acknowledgement}
\label{sec:reproducibility}

  
To ensure the reproducibility of the conducted experiments, corpus and code are available at the following repository: \url{https://gitlab.imt-atlantique.fr/research/student_query_misalignment}.
We would like to thank Ahmed-Aziz Boussaid for helping to conduct these experiments.

%
%
\bibliographystyle{IEEETran}
\bibliography{student_misalignment}
\end{document}